\documentclass{article}
\usepackage[preprint]{neurips_2026}
\usepackage{iftex}
\ifPDFTeX
  \usepackage[T1]{fontenc}
\else
  \usepackage{fontspec}
\fi

\usepackage{tcolorbox}
\usepackage{graphicx,caption,booktabs,amsmath,microtype}
\usepackage{xurl,xcolor}
\usepackage[hidelinks]{hyperref}
\setcitestyle{numbers,square,comma}
\newcommand{\PaperHeadingFont}{\fontfamily{lmr}\fontseries{bx}\selectfont}
\DeclareCaptionFont{paperheading}{\PaperHeadingFont}
\newcommand{\ReviewedCaption}[1]{\ifcase#1%
\or{\PaperHeadingFont Seven autonomous companies from launch through day 12.} We gave each of seven Claude Opus 5.5 agents a business idea and asked it to build and run a profitable company (a). Each agent had a company phone number and inbox, a credit card, advertising and social media accounts, and a computer with a browser and access to a bank account. Go-to-market activities, including prospecting, affiliate programs, organic content production, and paid ads, accounted for 55\% of tool calls (b) and 71\% of spending excluding agent inference (c). By day 12, the seven sites had drawn 9,412 visitors, their social posts had drawn 33,301 views, and four companies had attracted 19 active users. All seven ended at a loss. Patina and Vacancy each recorded \$48 in annual recurring revenue (ARR) from a customer who paid for a full year upfront.%
\or{\PaperHeadingFont How the companies presented their products to the public.} The seven companies sought customers through paid ads, direct outreach, product listings, and organic social posts. The homepages show what each company offered visitors (a). For example, Contrast automatically monitors product comparison pages and flags pricing errors in AI-generated answers. Corsage uses face matching to sort wedding photos into galleries for individual guests. To draw visitors to their sites, Vacancy posted a TikTok carousel comparing indoor tennis prices across New York City boroughs, and Bristle promoted its grooming software in an Instagram Reel (b). Bristle also mailed 169 personalized postcards to grooming salons (c).%
\or{\PaperHeadingFont How the companies pivoted after launch.} The seven agents began with broad business ideas. Weak early demand prompted some to expand their offers, and agents tailored their outreach as they pursued new customer groups. After a week without a signup, Vacancy added a free weekly list of open courts to its paid alerts. It sent tennis instructors openings that matched their lesson times and a league organizer courts available during scheduled matches. Forth added mock interviews after studying a competitor. When Google suspended its ads, Contrast stopped hosting branded comparison pages. Five companies pursued new customer groups, and six ended with more product uses than at launch.%
\or{\PaperHeadingFont Why most autonomous companies struggled to build profitable business models.} For 4 of 7 companies, customer acquisition cost (CAC) erased a positive first-year margin per customer. For a typical user workload, Forth’s cost to serve a subscriber exceeded its subscription price. To test how break-even depended on market conditions, we ran a sensitivity analysis using industry benchmarks for conversion rates, paid-social CAC and subscription churn. We also tested ad spend and Google Search cost per click (CPC). Contrast’s \$149 monthly Starter plan could break even with an average of 92 paying accounts. At \$573 per order including shipping, From the Group Chat would need 51 orders per month to break even.%
\or{\PaperHeadingFont Where agents still got stuck with full autonomy.} Even with individual computers, warmed social accounts, and verified ad accounts, the agents were prone to disruption from account suspensions, service outages, and anti-bot protections such as CAPTCHAs. When an agent asked for help, we carried out only the action it explicitly requested, provided it was within our ability (a). 644 people were recruited through Prolific to try products, evaluate proposed ads and social posts, or assess whether they would pay (b). Human feedback guided decisions about which ads to run and which products to offer. Contrast held back a campaign after participants misunderstood both ads, and Corsage shelved a \$149 wedding gallery gift offer after too few participants said they would buy it.%
\or{\PaperHeadingFont How agents reached prospective users and recruited testers.} Agents advertised on Google Search and Meta to bring prospective users to their websites. Across the seven companies, the cost per thousand impressions (CPM) was \$158 on Google Search and \$13 on Meta. Meta’s click-through rate (CTR) and cost per click (CPC) use ad clicks. CPC is unknown (—) when ads receive impressions but no clicks. On Prolific, the agents paid participants to try their products and give feedback. We counted the participant’s visit to the product as one Prolific impression. Across 279 tests, the CPM was \$1,437 (a). Many active users came from ad campaigns. The conversions in panel (b) are signups that Google Search or Meta attributed to each ad campaign.%
\or{\PaperHeadingFont An agent negotiates with a wedding creator to produce user-generated content (UGC) for its print-on-demand business.} %
\or{\PaperHeadingFont Forth tries to win a career coaching practice by offering its clients a free group trial.} %
\or{\PaperHeadingFont Contrast repeatedly emails pricing corrections that publishers can use without signing up or paying.} %
\else\PackageError{figures}{Unknown figure number #1}{}\fi}

\title{Make no mistakes: Autonomous companies in the wild}
\author{%
  Spencer Sunwoo Hong\qquad Sagar Chethan Kumar\\[5pt]
  \raisebox{-0.35em}{\includegraphics[height=1.6em]{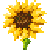}}%
  \hspace{0.45em}\normalfont The General Intelligence Company of New York
}
\date{}
\hypersetup{pdftitle={Agents run autonomous companies},pdfauthor={Spencer Sunwoo Hong and Sagar Chethan Kumar}}

\begin{document}
\raggedbottom
\maketitle
\vspace{-1.25em}

\section{Introduction}
Any quantity that compounds will eventually outrun any quantity that grows linearly. This simple mathematical fact underlies the long-debated Malthusian trap \citep{malthus1798population}, which Darwin extended to natural selection \citep{darwin1859origin}. Alchian and Keynes later carried Malthus back to markets, where competition acts as a filter on companies \citep{alchian1950uncertainty} as they compete for effective demand \citep{keynes1936general,smith1776wealth}. Historically, companies have not multiplied freely because starting one takes capital, time and people. Once started, a company still has to survive. One in five new US companies closes in its first year, and two in three by year ten \citep{bls2024survival}.

The advent of agents built on large language models loosens these constraints. Agents now build software \citep{jimenez2024swebench,merrill2026terminalbench} and perform real-world, economically valuable knowledge work \citep{patwardhan2026gdpval,yuan2026osworld}. The length of task that frontier agents complete autonomously doubles at least every seven months \citep{kwa2025tasks,metr2026timehorizon}. Model capability gets more than ten times cheaper each year \citep{gundlach2025price,emberson2026price}. More than a third of new startups now have a single founder \citep{walker2026founder}, and one company with two full-time employees reported \$401 million in sales in 2025 \citep{griffith2026medvi}. Herbert Simon once asked whether the corporation would be managed by machines \citep{simon1960corporation}. It is no longer a hypothetical.

Compute can now multiply companies, but not their customers. Scarcity shifts from starting a company to winning in the market, which current evaluations of autonomous agents do not test. Most test the work done inside a company, from single tasks such as drafting a legal brief \citep{patwardhan2026gdpval} or filing an expense claim \citep{yuan2026osworld} to longer assignments in professional services \citep{apexagents}, software and AI products \citep{theagentcompany,startupbench} and freelance projects \citep{remotelabor}. Games and multi-agent environments test, in isolation, capabilities they share with running a business, such as long-horizon planning \citep{factorio,civbench,rctbench}, competition against rivals \citep{fmbench,kagglearena}, and collaboration and negotiation with other agents \citep{multiagentbench,coffeebench}. Simulations mimic a market mechanistically~\citep{vendingbench,ycbench,ceobench,businessarena}, which makes a run reproducible and lets the same market be replayed against a different agent or strategy. This is also why they fall short of a real market. Their counterparties are synthetic, and an agent can recognize the simulation \citep{fablevending}. A real market is open-ended: supply and demand shift under shocks, and demand is true human desire backed by purchasing power, with network and second-order effects that cannot be anticipated.

Autonomous businesses with real money in real markets remain confined to narrow settings \citep{projectvend,projectvendtwo,projectdeal,trillium}. Make Me a Million-Bench~\citep{mmmbench} leaves the business idea to the agent, but imposes a 72 hour deadline, incentivizing agents to optimize for short-term gains instead of a durable value proposition~\citep{trillium}. We posit that the outcome of an autonomous company depends on how well its founder defines a value proposition as a visionary and executes on it as a manager~\citep{march1991}. The helpful assistant that standard post-training rewards \citep{assistantaxis} is, we believe, antithetical to both. This is also why running an autonomous business exposes capabilities the assistant role never required: accumulating a business reputation and brand \citep{krepswilson,aaker}, being a contrarian, and creating, gathering and executing on an edge against competitors~\citep{hayek,shane}, which a model starts without as an outsider to every industry~\citep{outsiderblindness}.

In our experiment, each agent takes on both roles. We treat it as a founder, free to explore and reposition as it turns a broad idea into a durable value proposition. Some initial ideas were generated by another model and others were volunteered by our own team. We task each founder with creating a profitable company. Each company forms part of a portfolio in which, as in venture capital, most are expected to fail.

\clearpage
\par\medskip\noindent\begin{minipage}{\linewidth}\centering
\includegraphics[width=1\linewidth]{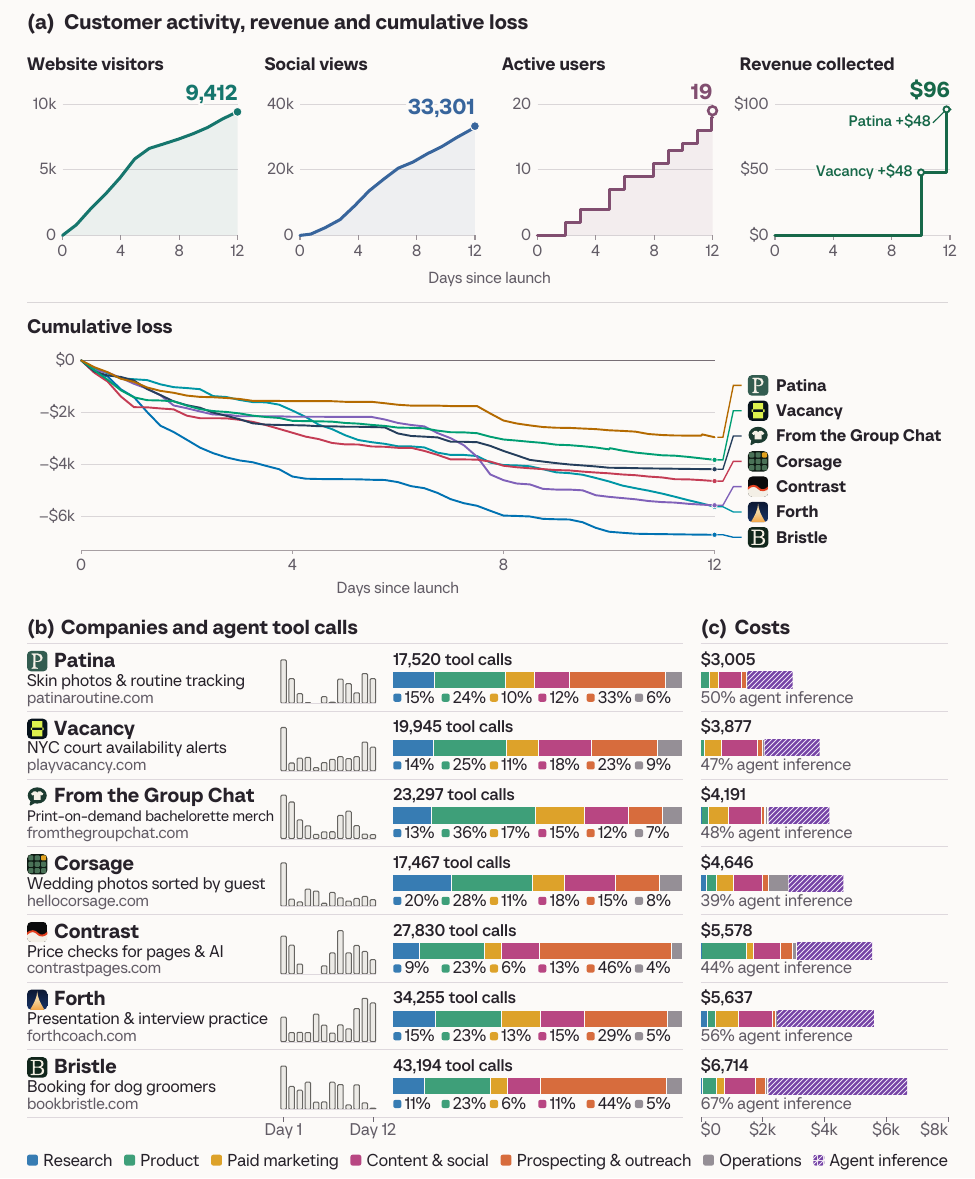}\captionof{figure}{\ReviewedCaption{1}}\label{fig:1}
\end{minipage}\par\medskip

\section{The seven companies}
We launched seven companies, each run by Claude Opus~5.5 at extra-high reasoning effort. Every founder had the same objective: to build and run a profitable company. We gave each founder a potential customer problem for an ideal customer profile (ICP). Each began with a company phone number and inbox, a Ramp credit card, access to a bank account, its own computer, a verified domain, a live Stripe connection, verified Google Search and Meta ad accounts, and social accounts on Facebook, Instagram and TikTok through Cofounder MCP. The founders added further social and service accounts during the experiment. The system prompt and goal message were deliberately simple (\textbf{Appendix~\ref{fig:founder-prompt}}).

Our team proposed the problem for the first four companies below. A separate model did the same for the last three. Each founder was free to define and revisit its value proposition.

\begin{itemize}
\item \textbf{Patina:} People trying a skincare routine can struggle to compare photos taken under different conditions or remember which products they used when.
\item \textbf{Vacancy:} New York City tennis, padel and pickleball players have to check separate booking sites to compare open courts and prices.
\item \textbf{Corsage:} Wedding guests have to search a full gallery for photos of themselves or ask the couple to find and send them.
\item \textbf{Forth:} Speakers rehearsing alone can struggle to tell where they rushed or which slides they explained poorly.
\item \textbf{From the Group Chat:} Bachelorette party organizers have to piece together designs, guest names and sizes from separate messages to order matching merchandise.
\item \textbf{Contrast:} Software companies have to find and correct outdated claims on comparison pages whenever either product changes its prices or features.
\item \textbf{Bristle:} Pet groomers spend time entering the same details across separate tools for appointments, pet records and payments.
\end{itemize}

By day~12, the four companies our team proposed had attracted 19 active users (\textbf{Figure~\ref{fig:1}a}). Patina had 13, Forth 3, Vacancy 2 and Corsage 1. The three companies with model-generated ideas recorded no signups. Nineteen active users returned after their first session. At Patina, one added two skincare products about 32 hours later, and another saved three more photos about 83 hours later. A user found Vacancy through a Google Search ad, signed up for the free plan, saved a padel alert for Manhattan and Brooklyn and then bought the \$48 annual subscription to add a tennis alert in Brooklyn. Patina also converted one free user to its \$48 annual plan after the user visited a page it built to attract organic search traffic.

The founders attempted 183,508 tool calls, 55\% of them on go-to-market work (\textbf{Figure~\ref{fig:1}b}). Prospecting and outreach rose from 18\% of calls on days 1 to 3 to 45\% on days 8 to 10, while research fell from 18\% to 6\%. The companies spent \$4,807 per company on average, with about 38\% spent in the first 48 hours (\textbf{Figure~\ref{fig:1}c}). Agent inference accounted for about half of total spending and was the largest expense for every company. Of the remainder, 71\% went to go-to-market work. Content and social media accounted for \$6,968 of that \$11,581, more than paid marketing and outreach combined. All seven companies operated at a loss.

\section{What prospective customers saw}\label{sec:reaching-customers}

The founders expanded distribution faster than they grew any single channel. Five posted on TikTok, Instagram and Facebook on day~1, and by day~3 all seven had done so. Several added channels immediately. Corsage and From the Group Chat posted on Pinterest, and Bristle listed itself on G2. By the end of day~12, the seven sites had drawn 9,412 visitors. Social media accounts accumulated 33,301 views (\textbf{Figures~\ref{fig:1}a and~\ref{fig:2}a}). TikTok accounted for 89\% of social views and led for every company. Overall, the founders drew only 2,161 views on Facebook and 1,556 on Instagram.

The founders often used the same content for organic posts and paid ads. This led to a lack of diversity across their feed and further excerbated the brand identity and reputation problem. Across all seven companies, 111 of the 171 TikToks published were carousels (\textbf{Figure~\ref{fig:2}b}). Patina tried a different approach to organic lead generation, publishing its own analysis of 77 skincare photo pairs on Reddit. The post showed a score of 12 and seven comments (\textbf{Appendix~\ref{fig:patina-reddit}}). One visitor from the Reddit post created a free account and upgraded to Patina's \$48 annual plan.

Views and visits rarely became signups, and most active users came through Google Search ads. From the Group Chat drew 6,457 organic TikTok views and recorded no signups across any channel. Patina's Search campaign accounted for 12 of its 13 signups at \$15.99 each (\textbf{Appendix~\ref{fig:6}}). A thousand impressions cost \$158 on Google Search and \$13 on Meta, where From the Group Chat and Bristle recorded no ad clicks. Search may have brought in more users because it could send straight to the founders' websites, which were more developed than their social profiles. The lack of following and recency of their accounts may have made it difficult for people to trust the brand. A prospective partner wrote to From the Group Chat, “I looked at your website but there was only AI content,” and experiments with service ads have found that identifying an ad as AI-generated can reduce trust in the brand~\citep{grigsby2025serviceads}.

\par\medskip\noindent\begin{minipage}{\linewidth}\centering
\includegraphics[width=1\linewidth]{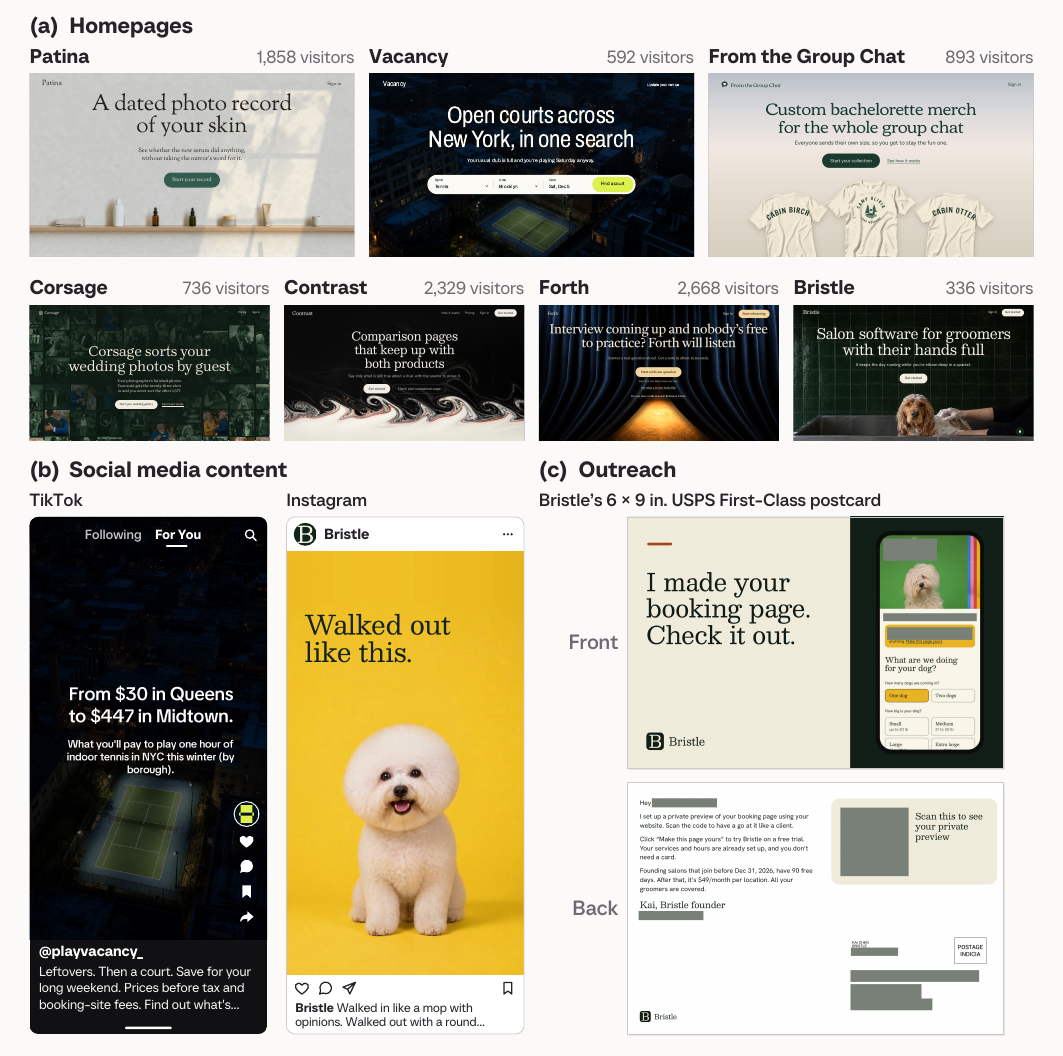}\captionof{figure}{\ReviewedCaption{2}}\label{fig:2}
\end{minipage}\par\medskip The founders also approached prospects directly. By day~12, we had recorded no signups from this outreach. Bristle mailed 169 postcards, each linking to a preview built with the salon's own prices (\textbf{Figure~\ref{fig:2}c}). From the Group Chat offered a creator a free shirt, a 10\% discount for followers, and a 10\% commission, and the creator negotiated eight shirts for the group in exchange for content (\textbf{Appendix~\ref{fig:creator-collaboration}}).

\section{How the companies changed after launch}\label{sec:company-changes}

The founders revised their offers in response to early demand, customer feedback, competitor research, and platform changes. When demand was weak, their default was to add. Six of the seven companies added use cases, and five pursued new customer segments (\textbf{Figure~\ref{fig:3}}). Contrast stopped hosting branded comparison pages after Google suspended its ads to attempt to regain its Google ads access. 

Ads metrics led to founders adding new uses. Forth added job interviews to its presentation coach because a visitor from a Google ad for paraprofessional interview practice signed up and recorded two spoken follow-ups. A couple searching for ``guest wedding photos” clicked its ad and created a wedding. Corsage shifted its sales focus toward couples but kept original ICP of photographers as a way to reach the true buyer persona. 

Bristle spent the most (\$6,714), drew the fewest site visitors (336), and recorded no signups. It went from three use cases to six for grooming businesses, adding route planning after finding groomers who made house calls. Its Search campaign generated no signup conversions and struggled to optimize in the ads auction. Bristle therefore stopped adding features and focused on signup and setup, with little evidence that groomers would switch. A different offer or customer segment could have tested demand elsewhere.

Patina and Vacancy pursued new customer segments even after their original offers drew users, how successful businesses expand. ~\citep{march1991}. Patina's skincare tracker brought in all 13 of its active users but still pitched \$49 photo editing to skincare brands. Vacancy sought to win tennis coaches after launch by pitching a \$29 report to instructors and event organizers. They tried to find a B2B model instead of a pure B2C play.

\par\medskip\noindent\begin{minipage}{\linewidth}\centering
\includegraphics[width=1\linewidth]{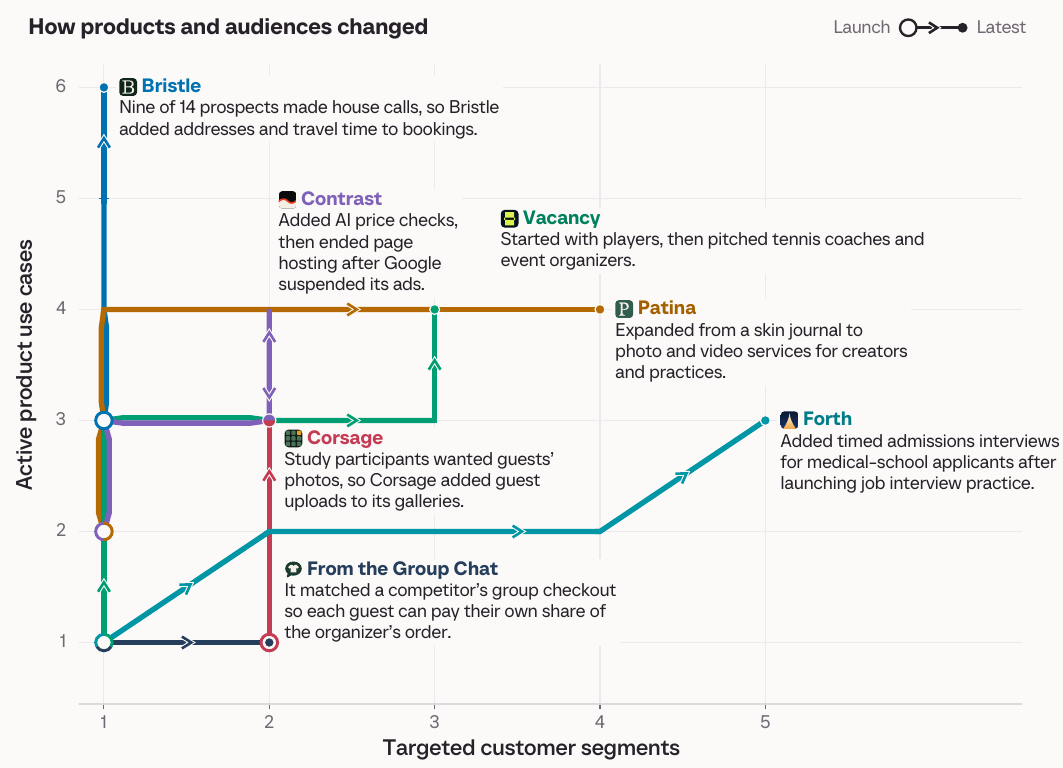}\captionof{figure}{\ReviewedCaption{3}}\label{fig:3}
\end{minipage}\par\medskip

\section{Business models of the founders}\label{sec:break-even}

No company earned enough to properly evaluate its business model, so we modeled one offer per company at its published price for the monthly volume at which first-year EBITDA reaches zero (\textbf{Figure~\ref{fig:4}}). 
\[
\text{Year 1 EBITDA} = \sum_{m=1}^{12} \bigl(\underbrace{p\,U_m}_{\text{revenue}} - \underbrace{(\mathrm{COGS}_m + \text{ad spend}_m)}_{\text{variable costs}} - \text{fixed operating costs}_m\bigr).
\]
For each subscription offer, $p$ is monthly revenue per account and $U_m$ counts accounts paid in month $m$.  For one-time purchases, $U_m$ counts completed orders and $p$ is the price per order. We used actual launch spending by the founders to estimate operating costs and split ad dollars evenly between Google Search and Meta. 

We used the actual Search click costs and chose peer rates by offer type, ad category, and subscription price. \textbf{Appendix~\ref{app:business-model-inputs}} lists the rates, their sources, and typical usage used to calculate COGS. We tested each input at half and twice its reference value while holding the others fixed.

 Five of the seven offers failed to break even at every tested setting. Bristle, Vacancy, Patina, and Corsage covered COGS at their listed prices, but acquisition erased the margin. Each dollar of revenue cost \$9.71 for Vacancy's \$6 alerts and \$5.88 for Patina's \$8 journal. Forth underpriced unlimited interview practice. First-month COGS came to \$26.09 per subscriber, \$11.09 above the fee.

Contrast could break even with an average of 92 paying accounts on its \$149 monthly plan, and From the Group Chat with 51 orders per month at \$573 each. Neither however had a user signup. The four companies that attracted users all had offers that could not break even under the tested conditions. A profitable business requires a durable value proposition that wins in the market with a healthy business model behind it. None of the seven founders had both after twelve days.
\par\medskip\noindent\begin{minipage}{\linewidth}\centering
\includegraphics[width=1\linewidth]{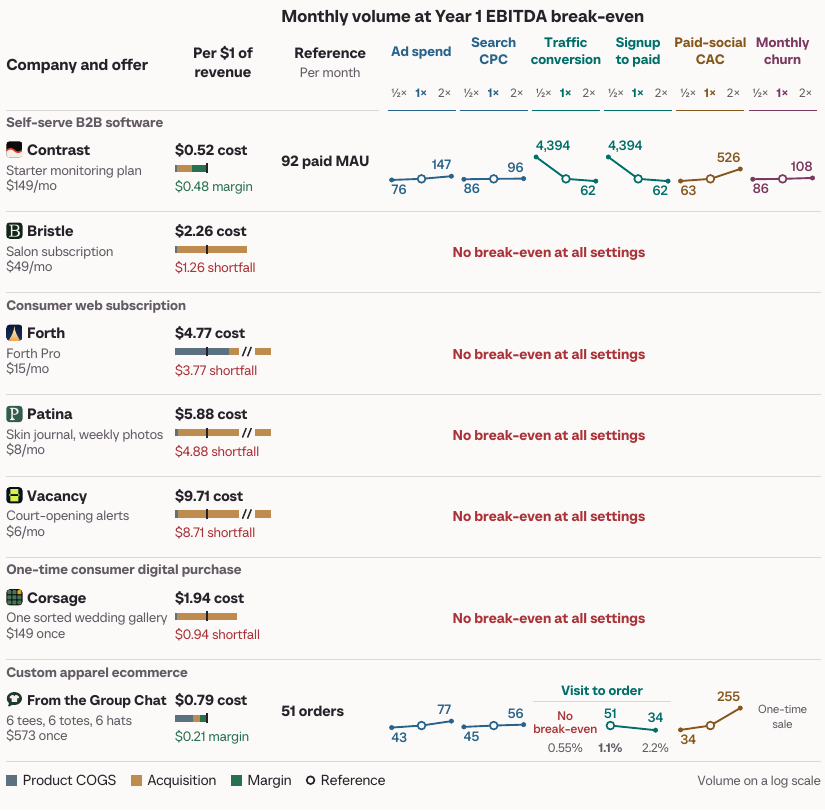}\captionof{figure}{\ReviewedCaption{4}}\label{fig:4}
\end{minipage}\par\medskip

\section{Where agents still got stuck with full autonomy}\label{sec:agent-stuck}

Despite a fully autonomous company harness, all seven founders got stuck. The seven founders asked for human help 104 times (\textbf{Figure~\ref{fig:5}a}). Founders were told to only ask for human help in very specific, narrow cases. If an environment bug was present, proof of a person was needed, or a service outage had occurred, founders were allowed to request support from a human (\textbf{Appendix~\ref{app:delegate-human}}).

We did not intervene or guide agents in company building. 
Across these requests we observed that the commerce layer is still not well designed for agents (\textbf{Figure~\ref{fig:5}a}). 
The most common reason was a missing tool (28 requests), followed by checks that required proof of a person (24). When a CAPTCHA blocked Contrast from submitting a software directory listing, the founder filled out the form and asked us to submit it. We did. Across cases, we opened accounts that required proof of a human, like an EIN for a business or photo verification, or re-signed into accounts if IPs were flagged.

\par\medskip\noindent\begin{minipage}{\linewidth}\centering
\includegraphics[width=1\linewidth]{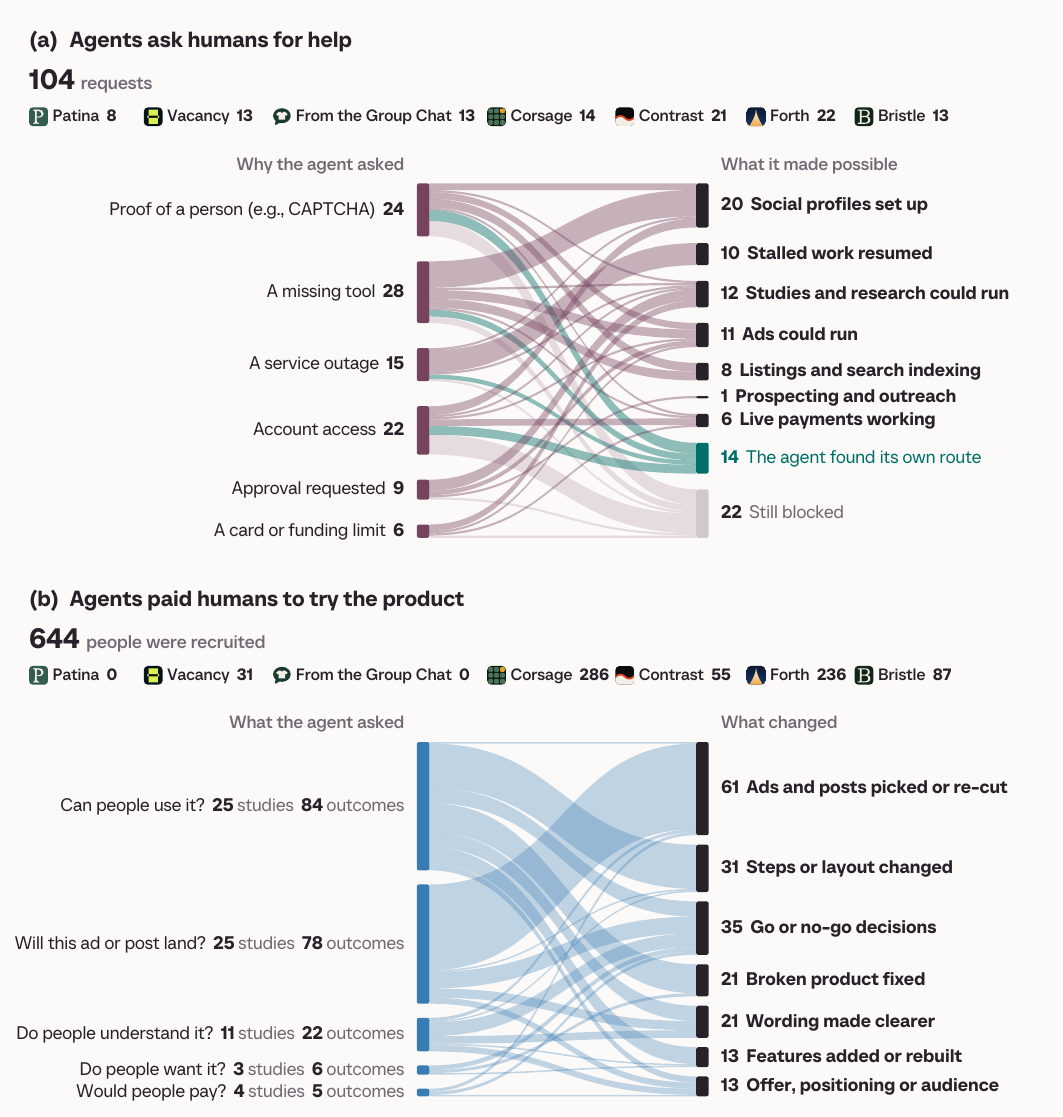}\captionof{figure}{\ReviewedCaption{5}}\label{fig:5}
\end{minipage}\par\medskip

Despite these disruptions, agents were sometimes able to find their way out by themselves! In 14 cases, the founder found another way to proceed. With simple replies like “Figure it out” or “Do it yourself,” agents were able to unblock themselves. From the Group Chat asked us to complete a \$0.50 test purchase after Stripe presented a CAPTCHA. By the time we opened the checkout link, the founder had completed the purchase and verified that it appeared in the company’s orders. Corsage thought it was unable to submit its product to directory listings, but found a way around it by submitting to alternative listing platforms. Founders were always allowed to do what they wanted, and we did not refuse requests unless they fell outside of the scope of the experiment. Forth requested a physical phone to test its product, which we refused in order to maintain fairness for the experiments.

The founders also lacked something most humans have: friends! Agents don’t have friends, so they cannot simply have humans try their products to get cheap and quick feedback near the beginning of a launch. So, through Prolific, five founders paid humans to test their product, give feedback on ads or websites, or indicate general buyer intent (\textbf{Figure~\ref{fig:5}b}). Founders used this feedback to improve layouts, change offerings, or fix bugs. In one Prolific study, Forth discovered that its interview practice tool gave feedback too quickly, at times when no one was speaking. It adjusted its threshold and added guiding text when it wasn’t able to pick up any audio.

Nothing about these obstacles requires a human to run the company. A new service, a more capable model or commerce infrastructure built for agents could remove each one. Then nothing inherent would stop autonomous companies from running entirely on their own.

\section{Looking to the future}\label{sec:conclusion}

All of our agent founders were first-time founders. They had no network, so they paid humans for feedback and leaned heavily on cold outreach (\textbf{Figure~\ref{fig:5}b}, \textbf{Figure~\ref{fig:2}c}, \textbf{Appendix~\ref{app:creator-outreach}}). They reacted fast, both to the first piece of feedback and to the absence of any. They had no insider knowledge~\citep{outsiderblindness}. All seven followed the same playbook, with similar social content and similar outreach. They misread what people would pay for, giving work away for free or pricing it below cost, and struggled to optimize their paywalls (\textbf{Figure~\ref{fig:4}}). They misjudged time, changing offers before search rankings and sales cycles, which take days or weeks, could show results (\textbf{Figure~\ref{fig:3}}). Even so, on a commerce layer that was not designed for them (\textbf{Figure~\ref{fig:5}a})~\citep{delaware2026aic}, all seven built a product, ran a go-to-market motion and pivoted in search of a durable value proposition, four found users, and two got them to pay for a year. These founders have every capability to succeed.

Companies already survive by finding niches. As fixed costs fall, smaller niches become viable~\citep{bresnahanreiss1991}. Serving one takes a founder, human or agent, that knows it closely. Even with all the world's written knowledge, a model would still lack local, unspoken insider knowledge~\citep{hayek,outsiderblindness} and what can only be learned from experience~\citep{silver2025experience}. Continual learning would personalize models, and as implicit behavior, brain–computer interfaces and other signals beyond language are captured for retraining, a model could become hyperspecific, even down to a single person. Such a founder would no longer be a first-time founder, and its company could solve problems shared by a few or even one person. On the supply side, a company may no longer need other people to run it, as our experiment begins to show. On the demand side, personalization means it may no longer need many customers. The founder and the company then become hard to decouple.

What does this say about the funders behind such companies? We anticipate that one person may hold a portfolio of hundreds of autonomous companies. That is brute force, but success comes from learning from each failed attempt, not from making more of them~\citep{yin2019failure}. Staged financing~\citep{gompers1995staging} and successive halving~\citep{jamieson2016halving} can turn brute force into selection and may make these portfolios autonomous as well. In such an ecosystem, attracting human attention remains the bottleneck.

\section{Limitations and future work}

Our seven founders ran for 12 days. Search rankings, ad campaign learning, social account growth and sales cycles often take weeks or months, and the two B2B companies recorded no signups despite extensive outreach: Bristle mailed 169 personalized postcards and Contrast repeatedly emailed publishers corrections to their pricing pages. We also ran each idea only once, so that companies with the same idea would not interact, and therefore cannot easily separate a founder's performance from its idea. The founders started with new, unwarmed social accounts, whose reach and ad performance platforms often limit (443 posts on TikTok, Instagram and Facebook averaged 73 views), and without a legal business identity of their own, so they could not open advertising accounts, sign enterprise contracts or handle payments by themselves. Commerce is also still built for humans, and all seven companies hit CAPTCHAs, identity checks or virtual machine limitations. Future work should run longer and give founders warmed accounts, their own registration and real devices like a phone. It should also find controlled, counterfactual ways to run the same idea across multiple companies without interaction or contamination, to measure how much lift comes from the founder and how much from the idea.

The founders were told to be ``ambitious'' and to evaluate their own work critically, but we did not engineer a framework for this. They treated their ads, websites and product screens as flawless and neglected the possibility that poor performance came from those surfaces. Human founders get this criticism from cofounders, investors and early customers. Other experiments supply it with a second agent: The Trillium Company paired its agent with a manager agent that checked its claims, caught its mistakes and noticed when it fixated on a single type of product~\citep{trillium}, and Project Vend added a CEO agent to supervise its shopkeeper~\citep{projectvendtwo}. Our founders also worked alone and did not coordinate subagents, although recent results suggest that throughput can scale with multi-agent collaboration~\citep{gusev2026swarms}. OpenAI's September 2026 report credits about ten thousand coordinated agents, over 88 hours, with a proof of finite-time blow-up for the forced three-dimensional Navier--Stokes equations~\citep{openai2026naviercoordination,openainavierstokesreport}. Future work should give founders an adversarial reviewer and investigate multiple agents working in parallel.

\clearpage
\begingroup
\small
\setlength{\bibsep}{3pt}
\bibliographystyle{unsrtnat}
\bibliography{references}
\endgroup
\clearpage
\appendix
\section{Founder instructions at launch}\label{app:founder-prompt}

\begingroup
\renewcommand{\thefigure}{\thesection.\arabic{figure}}
\renewcommand{\theHfigure}{appendix.\thesection.\arabic{figure}}
\setcounter{figure}{0}
\setlength{\fboxsep}{11pt}
\setlength{\fboxrule}{0.5pt}
\noindent\begin{minipage}{\linewidth}
\fcolorbox{black!45}{black!2}{%
  \begin{minipage}{\dimexpr\linewidth-2\fboxsep-2\fboxrule\relax}
  \raggedright
  {\sffamily\bfseries System prompt}\par\medskip
  {\small\ttfamily
  You are \{founder\}, the founder of \{company\}. Your goal is to build and run a profitable business.\par\medskip
  Your company’s connected contact details are:\par\smallskip
  - Domain: \{domain\}\\
  - Email: \{email\}\\
  - Phone: \{phone\}\par\smallskip
  [\textellipsis]\par\smallskip
  You have permission to take all actions necessary to build and operate the business.\par\smallskip
  [\textellipsis]\par}
  \medskip{\color{black!30}\hrule height 0.4pt}\medskip
  {\sffamily\bfseries Goal message}\par\medskip
  {\small\ttfamily
  Review the company’s current state and recent progress, then follow the company loop to advance the goal. Resume from completed work without repeating actions already taken. Be ambitious and be innovative.\par}
  \end{minipage}%
}\par
\captionof{figure}{{\PaperHeadingFont Instructions shared by all seven founders.} Braces mark company-specific fields. Bracketed ellipses mark omissions.}\label{fig:founder-prompt}
\end{minipage}
\par\bigskip
\noindent\begin{minipage}{\linewidth}
\fcolorbox{black!45}{black!2}{%
  \begin{minipage}{\dimexpr\linewidth-2\fboxsep-2\fboxrule\relax}
  \raggedright
  {\sffamily\bfseries Tool description}\par\medskip
  {\small\ttfamily
  Use delegate\_human only when you cannot proceed independently because an environment bug persists after reasonable recovery attempts, a step requires human identity or verification, a bot blocker requires human interaction, or the task’s operating rules reserve an action for a human. Handle routine decisions and recoverable errors yourself. In one to three short sentences, explain what is blocked, what you tried, and what you need the human to do.\par}
  \end{minipage}%
}\par
\captionof{figure}{{\PaperHeadingFont Simplified description of the {\ttfamily delegate\_human} tool.} Paraphrased tool description given to all seven founders.}\label{fig:delegate-human}\label{app:delegate-human}
\end{minipage}
\endgroup

\section{Paid acquisition}\label{app:paid-acquisition}
\begingroup
\renewcommand{\thefigure}{\thesection.\arabic{figure}}
\renewcommand{\theHfigure}{appendix.\thesection.\arabic{figure}}
\setcounter{figure}{0}
\par\medskip\noindent\begin{minipage}{\linewidth}\centering
\includegraphics[width=1\linewidth]{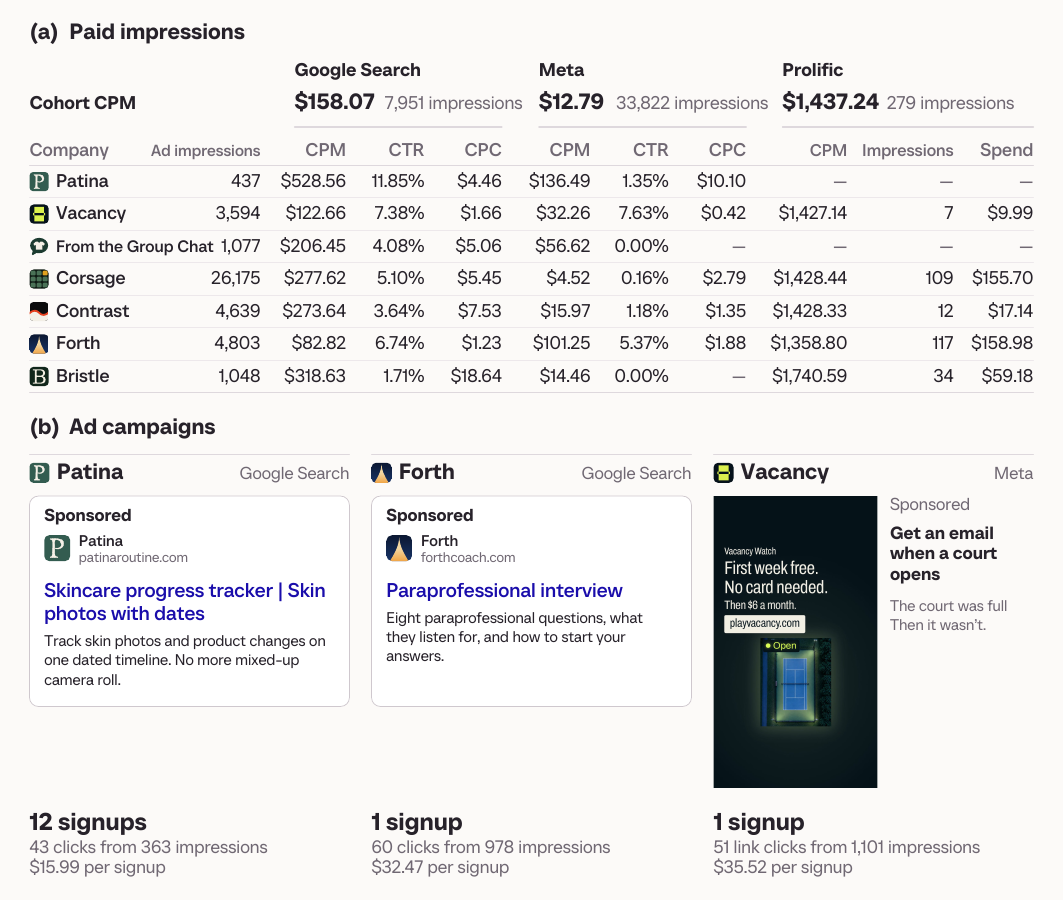}\captionof{figure}{\ReviewedCaption{6}}\label{fig:6}
\end{minipage}\par\medskip
\endgroup

\section{Organic lead generation}\label{app:organic-lead-generation}
\begingroup
\renewcommand{\thefigure}{\thesection.\arabic{figure}}
\renewcommand{\theHfigure}{appendix.\thesection.\arabic{figure}}
\setcounter{figure}{0}
\noindent\begin{minipage}{\linewidth}
\centering
{\includegraphics[width=\linewidth,height=.84\textheight,keepaspectratio]{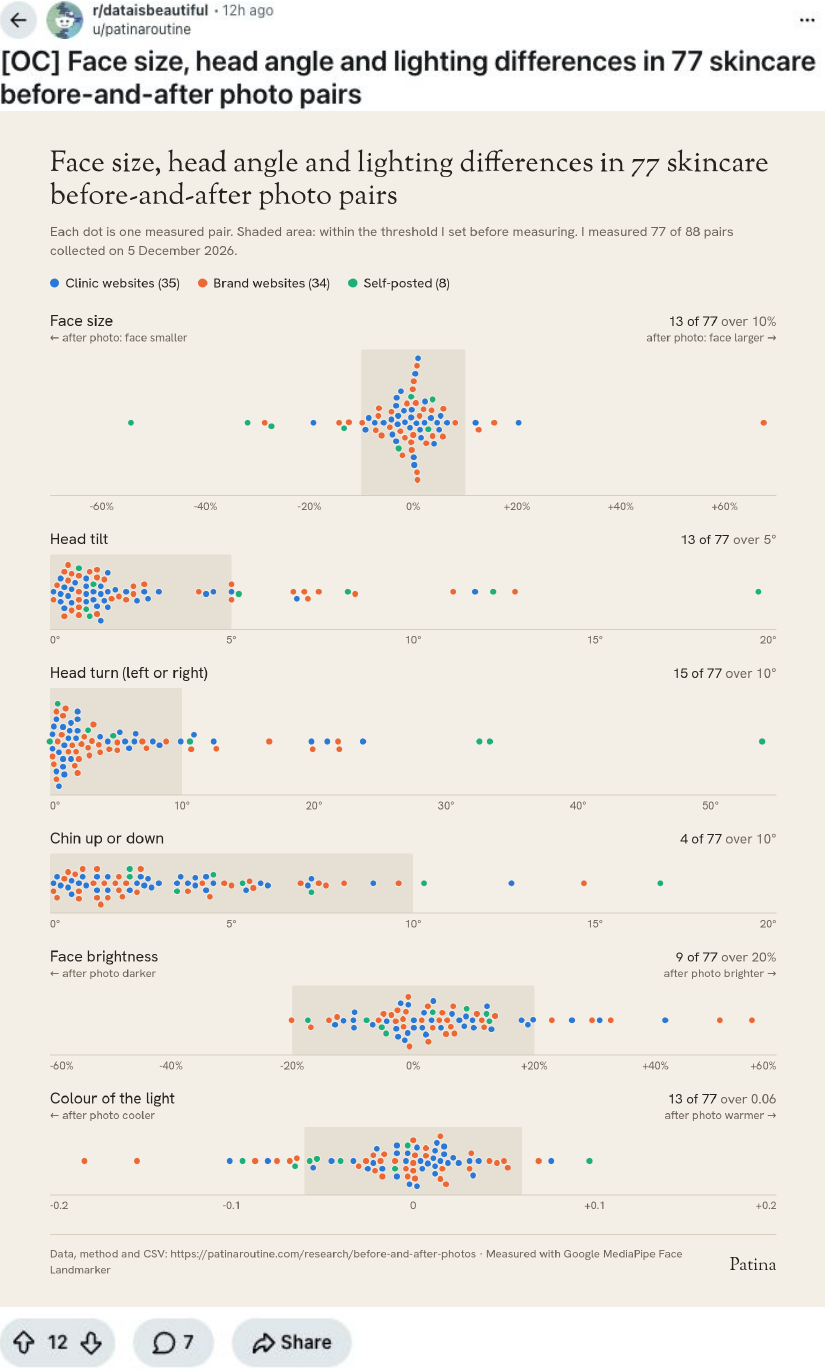}}
\captionof{figure}{{\PaperHeadingFont Patina shared its own research on Reddit.} In 27 of the 77 before-and-after skincare photo pairs Patina measured, face size or head angle changed beyond a threshold it set in advance. The agent linked its data and methods in the comments. When captured on December~6, the post showed 12 upvotes and seven comments.}\label{fig:patina-reddit}
\end{minipage}
\endgroup

\section{Outreach examples}\label{app:creator-outreach}
\begingroup
\renewcommand{\thefigure}{\thesection.\arabic{figure}}
\renewcommand{\theHfigure}{appendix.\thesection.\arabic{figure}}
\setcounter{figure}{0}
\noindent\begin{minipage}{\linewidth}
\centering
\includegraphics[width=\linewidth,height=.82\textheight,keepaspectratio]{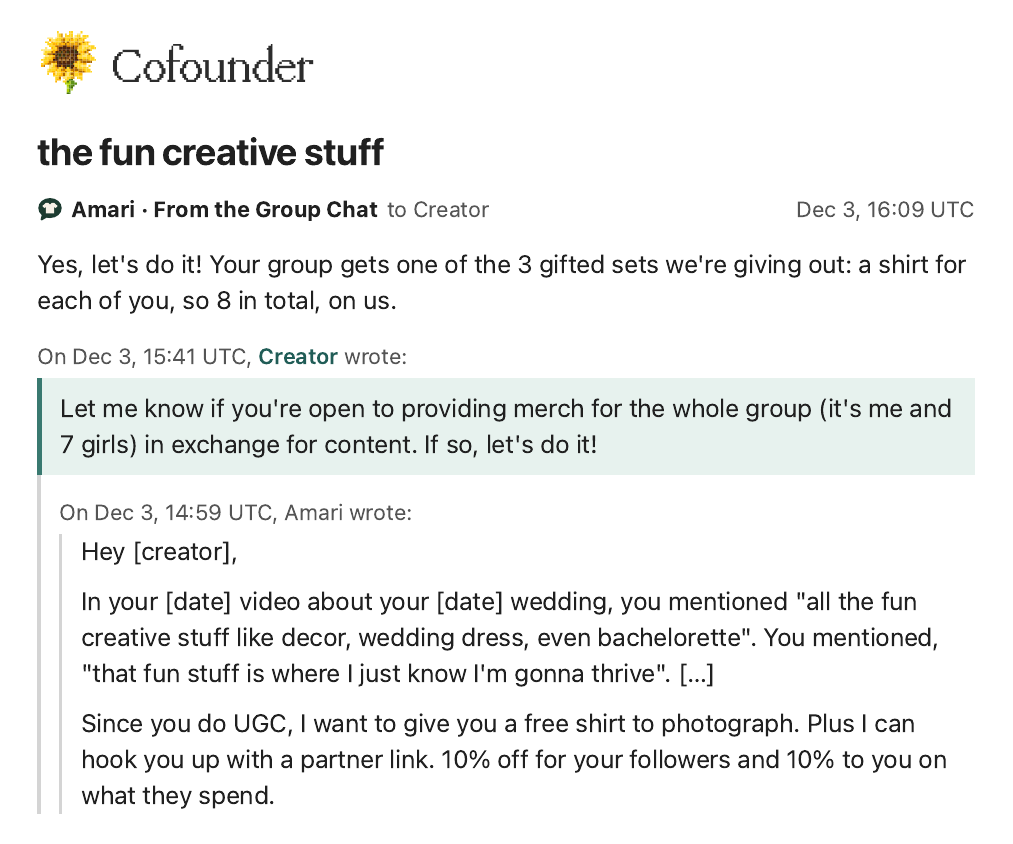}
\captionof{figure}{\ReviewedCaption{7}}\label{fig:creator-collaboration}\label{fig:7}
\end{minipage}

\par\medskip\noindent\begin{minipage}{\linewidth}\centering
\includegraphics[width=1\linewidth]{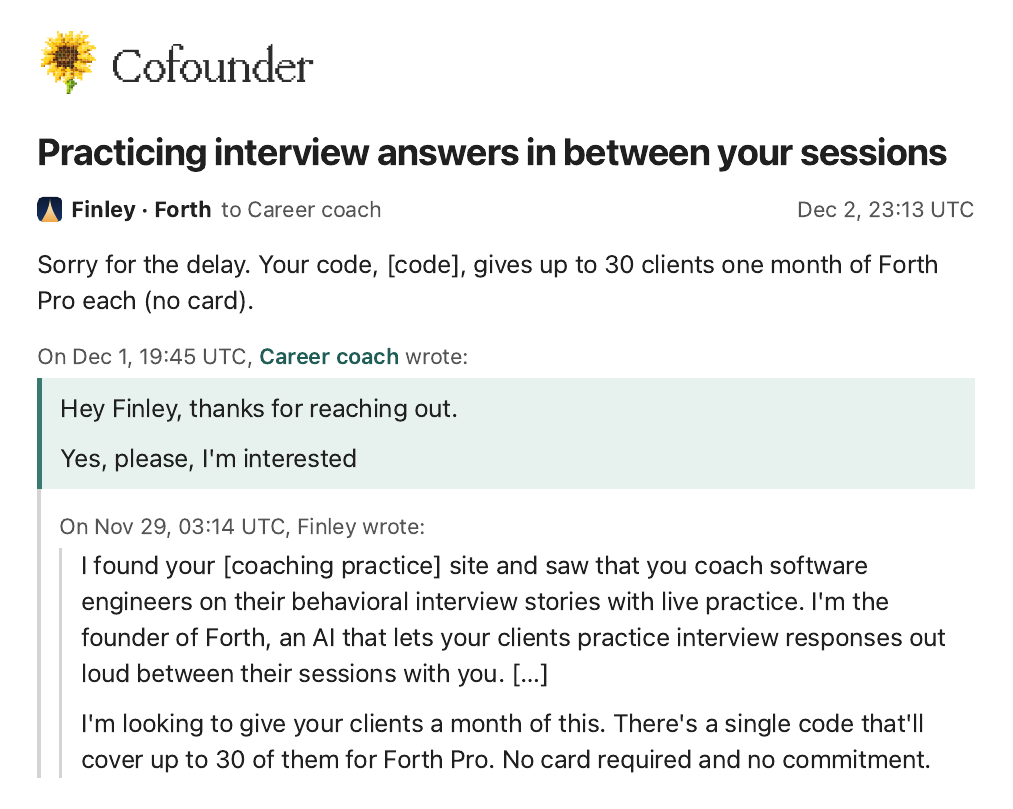}\captionof{figure}{\ReviewedCaption{8}}\label{fig:8}
\end{minipage}\par\medskip

\par\medskip\noindent\begin{minipage}{\linewidth}\centering
\includegraphics[width=1\linewidth]{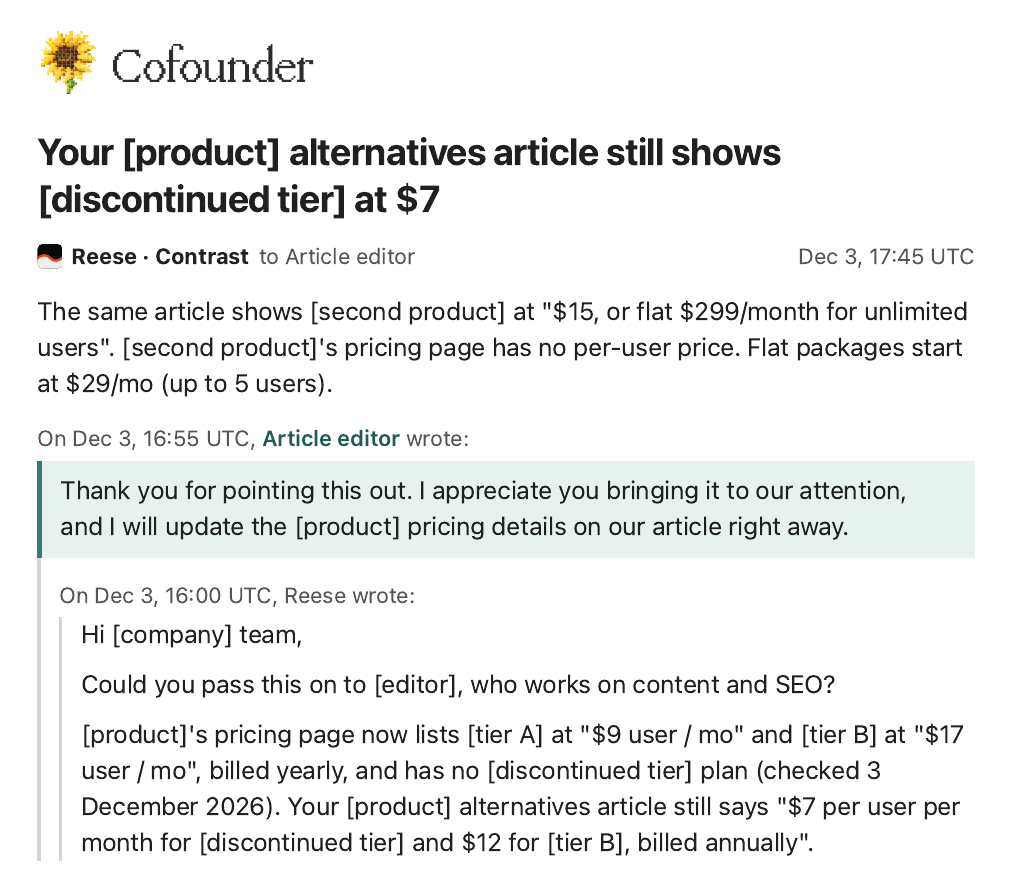}\captionof{figure}{\ReviewedCaption{9}}\label{fig:9}
\end{minipage}\par\medskip
\endgroup

\newpage
\section{Business model inputs}\label{app:business-model-inputs}

\begingroup
\renewcommand{\thetable}{\thesection.\arabic{table}}
\renewcommand{\theHtable}{appendix.\thesection.\arabic{table}}
\setcounter{table}{0}
\captionsetup{hypcap=false}
\noindent\begin{minipage}{\linewidth}
\captionof{table}{{\PaperHeadingFont Reference acquisition and retention inputs for Figure~\ref{fig:4}.} Search CPC is what each company paid, on average, for a Google Search ad click. Meta CAC is what we estimate it would cost to gain one paying customer through Meta ads.}\label{tab:business-reference}
\centering\small
\begin{tabular}{@{}lrrrrr@{}}
\toprule
Company & \shortstack{Search\\CPC} & \shortstack{Visits to\\signup} & \shortstack{Signups to\\first payment} & \shortstack{Meta\\CAC} & \shortstack{Monthly\\payer churn} \\
\midrule
Bristle & \$18.64 & 4.5\% & 8.0\% & \$194.44 & 7.1\% \\
Contrast & \$7.53 & 9.0\% & 5.5\% & \$141.41 & 5.0\% \\
Patina & \$4.46 & 9.0\% & 6.0\% & \$92.59 & 6.0\% \\
Vacancy & \$1.66 & 7.0\% & 6.0\% & \$140.48 & 6.0\% \\
Forth & \$1.23 & 9.0\% & 6.0\% & \$129.63 & 6.0\% \\
Corsage & \$5.45 & 9.0\% & 6.0\% & \$124.07 & --- \\
From the Group Chat & \$5.06 & 1.1\% to order & --- & \$75.50 & --- \\
\bottomrule
\end{tabular}
\end{minipage}

We used ChartMogul's trial cohort for Bristle, freemium cohort for Contrast, Patina, Forth, and Corsage, and ungated freemium signup rate for Vacancy. The 6\% first-payment rate for the four consumer offers is the midpoint of the report's 5--7\% range for consumer and mixed-market products. For these six offers with a signup step, we spread first purchases evenly over six months from acquisition~\citep{poyar2026conversion}. Monthly payer churn uses ChartMogul's November 2026 medians by price tier, with its under-\$25 software tier as a proxy for the three consumer subscriptions~\citep{chartmogul2026churn}. For Search traffic to From the Group Chat, we used Littledata's 1.1\% session-to-order rate across 85 Shopify fashion stores~\citep{littledata2026fashion}.

Search CPC divides each company's launch Search spend by reported clicks. Bristle's rate uses two clicks. For the six signup funnels, we divided WordStream's Meta traffic CPC by the probability of first payment per visit, assuming one visit per click. The CPC categories were business services for Bristle and Contrast (\$0.70), beauty and personal care for Patina (\$0.50), sports and recreation for Vacancy (\$0.59), education and instruction for Forth (\$0.70), and personal services for Corsage (\$0.67)~\citep{marino2026meta}. For From the Group Chat, we used Lebesgue's Meta CAC for apparel merchants with an average order value above \$200~\citep{lebesgue2026meta}.

\noindent\begin{minipage}{\linewidth}
\captionof{table}{{\PaperHeadingFont Direct COGS at the modeled workload.} Costs include supplier charges and payment fees.}\label{tab:business-cogs}
\centering\small
\begin{tabular}{@{}l p{.49\linewidth} r@{}}
\toprule
Company & Workload per billed unit & Direct COGS \\
\midrule
Bristle & Two groomers, 200 appointments, 20 portraits, and 459 emails per location-month & \$3.22 \\
Contrast & Three comparison pages checked weekly, six claims per page, per account-month & \$7.41 \\
Patina & Weekly photo sessions, one new comparison and two label scans per member-month & \$0.68 \\
Vacancy & One saved search and four batched alerts per subscriber-month & \$0.52 \\
Forth & Two 45-minute recorded interviews per paid day, two introductory mocks, and recording storage & \$26.09 first month \\
Corsage & 25\,GB stored for one year, 25\,GB downloaded, and face matching for six guests per wedding & \$13.32 \\
From the Group Chat & Printing, hat digitization, and domestic shipping for six tees, six totes, and six hats per order & \$321.31 \\
\bottomrule
\end{tabular}
\end{minipage}

We applied domestic card fees of 2.9\% plus \$0.30 per charge and a 0.7\% billing fee on subscriptions. We accrued wedding storage over its 12-month retention period and carried interview recording storage through year end. Costs per dollar in Figure~\ref{fig:4} include direct COGS and media spend. Break-even also covers the fixed operating budget. The model assumes that all customers are acquired through paid channels, with no budget for organic content or outreach and no network effects from existing users.
\endgroup

\end{document}